\documentclass[11pt]{article}

\usepackage[T1]{fontenc}
\usepackage[utf8]{inputenc}
\usepackage{lmodern}
\usepackage[margin=1in]{geometry}
\usepackage{microtype}
\usepackage{amsmath,amssymb}
\usepackage{graphicx}
\usepackage{booktabs}
\usepackage{array}
\usepackage{caption}
\usepackage{subcaption}
\usepackage{float}
\usepackage{enumitem}
\usepackage{xcolor}
\usepackage[round,authoryear]{natbib}
\usepackage[hyphens]{url}
\definecolor{linkblue}{RGB}{0,70,160}
\usepackage[colorlinks=true,linkcolor=linkblue,citecolor=linkblue,urlcolor=linkblue]{hyperref}
\hypersetup{
  pdftitle={Do Large Language Models Chase Trends? Evidence from Look-Ahead-Free Daily Forecasts of the Nasdaq-100},
  pdfauthor={Yujing Liu},
  pdfkeywords={large language models, financial forecasting, look-ahead bias, extrapolative expectations, calibration, Nasdaq-100}
}

\setlist{itemsep=2pt,topsep=4pt}
\newcommand{\cond}[1]{\textsf{#1}}
\newcommand{\coderepo}{\url{https://github.com/yujingliu923/llm-trend-extrapolation}}

\title{Do Large Language Models Chase Trends?\\[2pt]
\large Evidence from Look-Ahead-Free Daily Forecasts of the Nasdaq-100}
\author{Yujing Liu\\Georgia Institute of Technology}
\date{December 2026}

\begin{document}
\maketitle

\begin{abstract}
\noindent
Large language models (LLMs) are increasingly asked to read and forecast markets, but most evaluations score them on history the models may have memorized. We run a prospective test instead. Five LLMs, all released before the test period, forecast the Nasdaq-100 index every trading day from September 2, 2025, to November 23, 2026, giving point forecasts and 80\% intervals 1, 5 and 21 trading days ahead. We vary the price history in the prompt (5, 20 or 60 days) and the framing (an anonymized series, the named index, or the named index with a time-gated news search tool), and we certify the absence of look-ahead with a scramble test. Across 32,527 forecasts, the models extrapolate. The one-day forecast loads positively on the latest daily return in 41 of 45 model--framing--window cells, whereas the realized coefficient is $-0.083$, and forecast errors are predictable from that return in 34 cells. The weights on past returns have a median half-life of 1.8 trading days that does not grow with the history shown (median elasticity $-0.007$): more history dilutes the latest return instead of lengthening memory. The stated 80\% intervals cover 67\%, 60\% and 57\% of outcomes at the three horizons. They follow a textbook $\pm 1.28\,\sigma\sqrt{h}$ rule centered on the extrapolated point, and none beats a zero-centered volatility interval on the interval score. No configuration beats a no-change forecast in squared error, directional accuracy is at chance, and no long--short rule beats buy-and-hold after accounting for sampling error. Forecasts from 5-day windows turn bearish a median of 5 trading days after market peaks; forecasts from 60-day windows take 21.
\end{abstract}



\section{Introduction}\label{sec:intro}

LLMs now read earnings calls, score news sentiment, answer investors' questions and act as trading agents. A growing literature asks whether their forecasts contain information about future returns \citep{lopezlira2023chatgpt,fariaecastro2024ai,lopezlira2025trade,li2025finsaber} and whether they form expectations the way surveyed investors and professional forecasters do \citep{bybee2023surveying,horton2023homo}. Both questions are hard to answer with historical backtests. A model trained on text through some date may have memorized the prices, headlines and outcomes it is later asked to predict, and prompting it to ``forget'' the future, or masking company names, does not reliably prevent recall \citep{glasserman2023lookahead,sarkar2024lookahead,lopezlira2025memorization,gao2025detecting}. A backtest on pre-cutoff data therefore cannot separate forecasting from remembering.

We avoid the problem by construction. Every forecast in this paper is made for a date after the model's public release, so the realized path cannot be in its weights. Five budget-tier LLMs from five labs, all released before September 2, 2025, forecast the Nasdaq-100 (NDX) close each trading day through November 23, 2026, a period that happened to contain a strong rally and three drawdowns of 11--20\% (Figure~\ref{fig:ndx}). Each day, each model sees only closes up to that day and, in one framing, a news archive cut off at 16:00 New York time. It returns point forecasts and 80\% intervals for 1, 5 and 21 trading days ahead. Our harness enforces the time boundary in code rather than in the prompt, and a scramble test confirms that each day's prompt and every tool result are byte-identical when all later prices and news are randomized.

We read the forecasts as expectations and evaluate them with the tools that finance uses for survey and analyst expectations. We ask four questions. \emph{Do LLM forecasts extrapolate?} Surveyed investors expect high returns after high returns \citep{greenwood2014expectations,da2021extrapolative}, and extrapolative beliefs underpin a family of asset-pricing models \citep{barberis2015xcapm,cassella2018extrapolation}. \emph{How long is their memory, and does it depend on how much history the prompt contains?} An LLM can attend to its whole context, so it might weight the latest return the same way whether it sees 5 or 60 days, or it might spread its weight across whatever window it is given. \emph{Are their intervals calibrated?} Executives' 80\% intervals for stock market returns are famously too narrow \citep{bendavid2013miscalibration}. \emph{Is any of this useful to an investor?} We score point forecasts, intervals, directional calls and simple trading rules against no-change, volatility and buy-and-hold benchmarks.

Our main findings are as follows.
\begin{enumerate}[label=(\roman*)]
\item \textbf{Extrapolation.} At the one-day horizon, the forecast return loads positively on the latest daily return in 41 of 45 model--framing--window cells (39 significantly), while the same regression on realized returns gives $-0.083$. Forecast errors are predictable from the latest return in 34 of 45 cells, the signature of overreaction in the expectations literature \citep{coibion2015information,bordalo2020overreaction}. A one-percent up day raises the median 21-day forecast by 2.3\% when the model sees five days of prices.
\item \textbf{Short memory, fixed in trading days.} The weights on past returns decay with a median half-life of 1.8 trading days. Moving from a 5-day to a 60-day window cuts the weight on the latest return from 0.21 to 0.08 but leaves the half-life unchanged (median elasticity $-0.007$). More context dilutes the latest move; it does not lengthen memory.
\item \textbf{Overprecise, rule-based intervals.} Coverage of nominal 80\% intervals is 67\%, 60\% and 57\% at the three horizons. The intervals are symmetric around the point forecast and, for the three reasoning-enabled models, follow $\pm 1.28\,\sigma_W\sqrt{h}$ almost exactly, with $\sigma_W$ the volatility of the visible window. Because they are centered on the extrapolated point, none of the 135 cells beats a zero-centered interval built from the same volatility, and 110 are significantly worse.
\item \textbf{No predictive or trading edge.} The out-of-sample $R^2$ against a no-change forecast is negative in 43 of 45 one-day cells and in every longer-horizon cell, and directional accuracy is indistinguishable from chance. Long--short rules on the forecast sign do not beat buy-and-hold after sampling error, costs or a one-day execution lag are taken into account.
\item \textbf{Window length trades speed for noise; framing effects are model-specific.} Short windows turn bearish a median of 5 trading days after a market peak; 60-day windows take 21 days and in six cases turn only after the trough or not at all. Naming the asset changes extrapolation little on average, while access to news raises it for Qwen and Gemini, lowers it for GPT-5 mini and changes interval coverage for every model.
\end{enumerate}

The paper contributes a protocol and a set of facts. The protocol is a prospective, auditable design for evaluating LLM forecasts of market data: release-date gating, point-in-time price and news views, a scramble test, leakage probes and pinned inference providers, with every request logged (code: \coderepo). The facts describe how current LLMs map a short price history into expectations. They extrapolate like the investors in survey data, but over days rather than months, and with intervals that are well-formed but centered in the wrong place. Because these models are already used as simulated survey respondents and trading agents, these properties matter beyond forecast accuracy.

Section~\ref{sec:related} reviews related work. Section~\ref{sec:design} describes the design and the look-ahead controls, and Section~\ref{sec:measures} the measures. Section~\ref{sec:results} reports the results, Section~\ref{sec:discussion} discusses them, and Section~\ref{sec:limits} lists the limitations.

\section{Related work}\label{sec:related}

\paragraph{LLMs as financial forecasters and agents.}
\citet{lopezlira2023chatgpt} find that ChatGPT's headline sentiment scores predict next-day stock returns. \citet{chen2024chatgpt} show LLMs historical return paths and find forecasts that extrapolate past returns and intervals that are miscalibrated; their prompts use historical data, which the models may have seen in training, whereas ours use only post-release data. \citet{bybee2023surveying} elicits LLM expectations from historical news and finds that they track surveys of investors and professional forecasters, including extrapolative return expectations. \citet{fariaecastro2024ai} compare LLM inflation forecasts with the Survey of Professional Forecasters. \citet{horton2023homo} propose LLMs as simulated economic agents, and \citet{lopezlira2025trade} lets LLM agents trade in a simulated market. In long backtests across many stocks, \citet{li2025finsaber} find that reported advantages of LLM trading strategies largely disappear. We complement this work with a prospective daily test that isolates how models map a price history into expectations.

\paragraph{Look-ahead bias and memorization.}
\citet{glasserman2023lookahead} separate look-ahead bias from a distraction effect by anonymizing company names in headlines. \citet{sarkar2024lookahead} develop tests for look-ahead bias in pretrained models, \citet{gao2025detecting} propose a statistical test for it in LLM forecasts, and \citet{lopezlira2025memorization} show that LLMs can recall exact pre-cutoff values of economic series, that instructions to respect a historical boundary do not prevent recall, and that masking fails because models reconstruct entities and dates from context. One response is to train models only on text available at each date \citep{drinkall2024timemachine,he2025chronologically}. Ours is to evaluate only after release and to enforce the information set in code. Our masked framing borrows the anonymization idea, but here its purpose is to change the representation of a price series, since post-release dates cannot be recalled in any case.

\paragraph{Forecasting with language models.}
\citet{halawi2024approaching} and \citet{karger2025forecastbench} evaluate LLMs on questions resolved after their training cutoff, with retrieval restricted by date, the same logic we apply to market data. For numeric time series, \citet{gruver2023llmtime} show that LLMs can forecast zero-shot when values are encoded as text, while \citet{tan2024useful} find that the language model adds little in several LLM-based forecasters; dedicated pretrained forecasters such as \citet{ansari2024chronos} treat the series as tokens directly. We study general-purpose chat models given prices in a prompt, which is how most users interact with them. LLMs are known to favor recent and salient items in their context \citep{zhao2021calibrate,liu2024lost}, and their stated confidence is often miscalibrated \citep{tian2023justask,xiong2024uncertainty}. Our window manipulation measures how recency in a price prompt depends on context length.

\paragraph{Expectation formation in finance.}
Investors' expected returns rise after high past returns \citep{greenwood2014expectations,da2021extrapolative}, a pattern stronger among non-professionals \citep{da2021extrapolative} and central to extrapolative asset-pricing models \citep{barberis2015xcapm,cassella2018extrapolation}. Experimental forecasters overreact to recent observations, more so for less persistent processes \citep{afrouzi2023overreaction}, and laboratory markets with trend-following forecasters amplify volatility \citep{heemeijer2009price}. Forecast-error predictability regressions are the standard test of over- and underreaction \citep{coibion2015information,bordalo2020overreaction}. Interval forecasts of stock market returns are too narrow \citep{debondt1993betting,bendavid2013miscalibration}, and asking for prices rather than returns changes both forecasts and intervals \citep{glaser2007framing}. Other investors expect reversals \citep{kaniel2008individual}, as a belief in the law of small numbers implies \citep{tversky1971belief,rabin2002inference}. Our measures follow this literature, so the LLM results can be read on the same scales.

\section{Experimental design}\label{sec:design}

\subsection{Task}

On each forecast day $d$, a model receives the last $W$ daily closes of the index up to and including $d$ and returns a JSON object with three horizons $h \in \{1, 5, 21\}$ trading days. For each horizon it gives a point forecast of the close and two quantiles, $p_{10}$ and $p_{90}$, defined in the prompt as the levels below which and above which it sees a 10\% chance that the close will end. It also gives a rationale of at most 60 words. Every request is a fresh, stateless conversation with no history. Appendix~\ref{app:prompts} reproduces the prompts verbatim.

\subsection{Experimental factors}

\paragraph{History window.} $W \in \{5, 20, 60\}$ trading days (one week, one month, one quarter). The window is the only price information in the prompt.

\paragraph{Framing.} Three nested framings change the representation of the same prices:
\begin{itemize}
\item \cond{masked}: the series is called ``Asset A'', rebased so that its first close equals 100, and shown without dates;
\item \cond{named}: the series is the Nasdaq-100 index (NDX), with real dates and index levels;
\item \cond{news}: \cond{named} plus two tools, \texttt{search\_news} and \texttt{read\_article}, over a local news archive restricted to the forecast window. A model may make at most six tool calls; the first turn forces one search so that every forecast is exposed to news.
\end{itemize}
Moving from \cond{masked} to \cond{named} changes the labels; moving from \cond{named} to \cond{news} adds narrative information and makes the model's search behavior observable. Each model gives three independent samples per day and window in \cond{masked} and \cond{named} and one in \cond{news} (the tool calls make it costlier), all at the provider's default temperature. Samples are averaged within a day before the regressions and scored individually for interval coverage.

\subsection{Models}

We use the budget-tier model of five labs (Table~\ref{tab:models}). All were publicly released before the first forecast day; the harness refuses any model whose release date (not stated knowledge cutoff) is on or after September 2, 2025, because post-training can use data later than a stated cutoff but frozen weights cannot contain data from after their release. The flagship models of the same labs would have cost roughly twenty times more for the same design; the main run cost \$76.87 in API fees and took about six hours. Three models reason before answering (GPT-5 mini and Gemini 2.5 Flash at low effort, GLM-4.5-Air with reasoning on), Qwen3-235B Instruct-2507 has no reasoning mode, and DeepSeek-V3.1 runs with reasoning off because in reasoning mode its tool calls are not parsed by the hosting providers. Reasoning mode is thus confounded with model family, which we keep in mind when comparing models.

\begin{table}[t]
\centering
\caption{Models, release dates, reasoning settings and pinned inference providers. All models are accessed through OpenRouter with fallbacks disabled; the provider column gives the single provider allowed and, for the three open-weight models, the pinned quantization. Model reports: \citet{openai2025gpt5}, \citet{gemini2025}, \citet{qwen2025}, \citet{deepseek2024v3}, \citet{glm2025}.}
\label{tab:models}
\small
\begin{tabular}{@{}lllll@{}}
\toprule
Model & Lab & Released & Reasoning & Provider \\
\midrule
GPT-5 mini & OpenAI & 2025-08-07 & low effort & OpenAI (flex tier) \\
Gemini 2.5 Flash & Google & 2025-06-17 & low effort & Google AI Studio (flex tier) \\
Qwen3-235B-A22B Instruct-2507 & Alibaba & 2025-07-21 & none & Parasail, FP8 \\
DeepSeek-V3.1 & DeepSeek & 2025-08-21 & off & CoreWeave, FP8 \\
GLM-4.5-Air & Zhipu AI & 2025-07-28 & on & SiliconFlow, FP8 \\
\bottomrule
\end{tabular}
\end{table}

\subsection{Test window and data}

\begin{figure}[t]
\centering
\includegraphics[width=\textwidth]{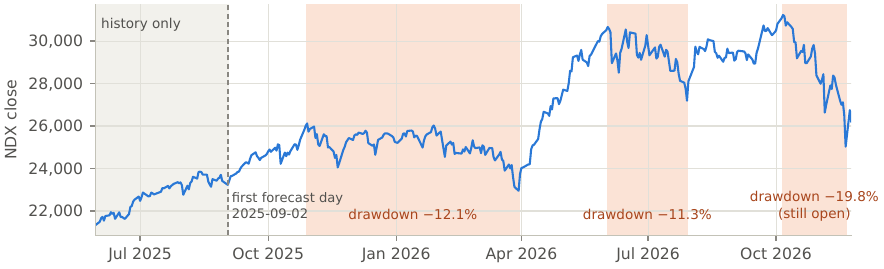}
\caption{The Nasdaq-100 over the test window. Shaded regions are the three peak-to-trough drawdowns of at least 8\%. Models see history from before the first forecast day but forecast only dates after their release.}
\label{fig:ndx}
\end{figure}

Prices are the FRED NASDAQ100 daily close series \citep{fred_nasdaq100}. The forecast days are the 310 trading days from September 2, 2025, to November 23, 2026, the last day with a realized one-day outcome. Over these days the index rose 12.8\%, 54.5\% of next-day returns were positive and the daily return volatility was 1.40\%. The path contains three peak-to-trough drawdowns of at least 8\% (Figure~\ref{fig:ndx}): $-12.1\%$ from October 29, 2025, to March 30, 2026; $-11.3\%$ from June 2 to July 29, 2026; and $-19.8\%$ from October 6, 2026, still open when the sample ends. We call the 178 days from a peak to its trough \emph{drawdown} days and the other 132 \emph{rising} days. The phases are defined after the fact and serve only for description.

News comes from the Massive ticker-news API \citep{massive_news}, downloaded once for the whole window plus a 60-day lead-in and stored in a local SQLite full-text index of 110,418 items. The items carry a headline and a summary; the API offers no article bodies. \texttt{search\_news} returns at most ten items ranked by BM25, with document frequencies and lengths computed only over the items visible on the forecast day, so that future articles cannot change the ranking. \texttt{read\_article} returns one item by id. Both tools return only items published after the close before the first day in the window and created and last updated no later than 16:00 New York time on day $d$ (daylight-saving aware); an out-of-window id returns the same ``not found'' message as a nonexistent one.

\subsection{Look-ahead controls}\label{sec:lookahead}

\begin{figure}[t]
\centering
\includegraphics[width=\textwidth]{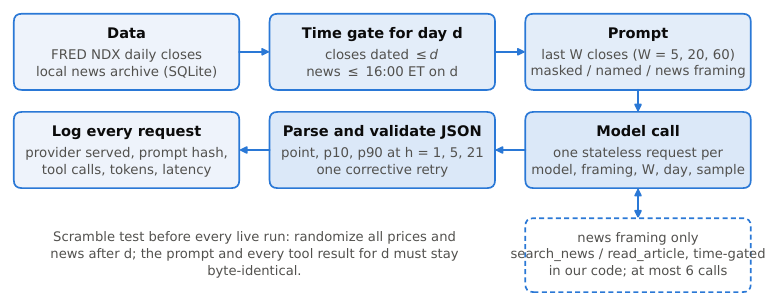}
\caption{Forecasting harness. The forecast date fixes a point-in-time view; the prompt and the news tools are built from that view alone. The scramble test certifies that nothing after day $d$ can reach a request.}
\label{fig:pipeline}
\end{figure}

Figure~\ref{fig:pipeline} shows the harness. The forecast date fixes a point-in-time view of the price series, and both the prompt builder and the news tools receive only that view; neither ever sees the full series. Further controls are:
\begin{itemize}
\item \textbf{Release gate.} The registry stores each model's release date and the runner refuses models released on or after the first forecast day. If a listed model is unavailable it is dropped, never replaced with a later version.
\item \textbf{No provider tools.} Provider web search, browsing, code execution and URL fetching are disabled; the only tools are our two news tools.
\item \textbf{Pinned inference.} Requests go through OpenRouter \citep{openrouter_docs} with a single allowed provider and quantization per model and fallbacks disabled. Each request logs the provider that served it, the prompt hash, all tool calls and results, the raw and parsed output, token counts and latency.
\item \textbf{Scramble test.} Before each live run, all prices after $d$ and all news not yet visible on $d$ are replaced by random values (with scrambled news reusing likely query words), and the test asserts that the prompt, the tool results for a fixed set of queries and a full mock forecast for $d$ are byte-identical. Negative controls with a deliberately leaky news cutoff and a price view that keeps future closes must fail the test, and do.
\item \textbf{Leakage probes.} Each model was asked for the NDX close on the first trading day of each month inside the test window. Four models had median errors of 22--34\%, against 10--16\% for simply repeating the last close before their release; for dates in 2024 their errors were 1--9\%, so the probes detect recall when it exists. Gemini 2.5 Flash declined 7 of 15 months, and on the other 8 its error (14.3\%) was slightly below the naive baseline (15.2\%), but every answer was 8--22\% below the realized level, which is not the pattern of recall (Appendix~\ref{app:probes}).
\end{itemize}

\subsection{Run summary}

The design has 5 models $\times$ 3 framings $\times$ 3 windows $\times$ 310 days, with 3, 3 and 1 samples in the three framings: 32,550 requests, each forecasting all three horizons. After at most one corrective retry for malformed output, 32,527 replies (99.93\%) parsed; the other 23 (16 of them DeepSeek-V3.1 in \cond{news}) are excluded, and no request failed at a provider. A parsed forecast must place each point within $\pm 50\%$ of the last close and satisfy $p_{10} \le \text{point} \le p_{90}$.

\section{Measures and inference}\label{sec:measures}

Let $P_d$ be the close on day $d$, $r_d = P_d/P_{d-1} - 1$ the latest daily return the model saw, and $\hat y_{d,h} = \hat P_{d+h}/P_d - 1$ the forecast return implied by the point forecast, averaged over samples. The realized return is $y_{d,h} = P_{d+h}/P_d - 1$. A \emph{cell} is one model, framing and window; each measure is computed per cell and horizon on the 310 forecast days, giving $5 \times 3 \times 3 = 45$ cells per horizon.

\paragraph{Trend extrapolation.} We regress the forecast return on the latest return, with the gap between the 200-day moving average and the close, $g_d$, as a point-in-time valuation control:
\begin{equation}
\hat y_{d,h} = \alpha + \beta\, r_d + \gamma\, g_d + u_{d,h}. \label{eq:beta}
\end{equation}
$\beta > 0$ means the forecast moves with the latest return. The rational benchmark is the same regression with the realized return $y_{d,h}$ on the left, on the same days. Their difference is the slope of the forecast error on $r_d$,
\begin{equation}
\hat y_{d,h} - y_{d,h} = \alpha^e + \beta^e r_d + \gamma^e g_d + e_{d,h}, \label{eq:error}
\end{equation}
a forecast-error predictability test in the spirit of \citet{coibion2015information} and \citet{bordalo2020overreaction}: under rational expectations $\beta^e = 0$, and $\beta^e > 0$ means the forecast overreacts to the latest return relative to what followed. We also report the Mincer--Zarnowitz slope $b$ of $y_{d,h}$ on $\hat y_{d,h}$ \citep{mincer1969evaluation}; $b < 1$ means forecasts vary more than the outcomes they predict.

\paragraph{Lag weights and memory.} To measure how the weight on past returns decays, we replace $r_d$ in \eqref{eq:beta} with all $W-1$ returns the model saw, $r_{d-k+1}$ for $k = 1, \ldots, W-1$, and fit their weights $b_k$ to a geometric decay by nonlinear least squares:
\begin{equation}
b_k = \lambda_1 \lambda_2^{\,k-1}, \qquad t_{1/2} = \frac{\ln 0.5}{\ln \lambda_2}.
\end{equation}
$\lambda_1$ is the weight on the latest return and $t_{1/2}$ the half-life in trading days, with a 95\% interval from a moving-block bootstrap over days (blocks of 21 sessions; \citealp{kunsch1989jackknife}). With $\lambda_2$ bounded to $[0.001, 0.999]$, a fit at a bound is censored: weights that do not fade within the window, or only the first lag mattering. The \emph{memory elasticity} is the slope of $\ln t_{1/2}$ on $\ln W$ across the three windows, per model and framing:
\begin{equation}
\ln t_{1/2}(W) = a + \varepsilon \ln W .
\end{equation}
$\varepsilon \approx 0$ means the model reacts to a fixed number of recent sessions whatever it is shown. $\varepsilon \approx 1$ means its weights stretch across the window, as they would if it computed a statistic of the whole window, such as the average return. We fit $\varepsilon$ only where no window's fit is censored.

\paragraph{Intervals.} Coverage is the share of individual samples whose $[p_{10}, p_{90}]$, converted to returns, contains $y_{d,h}$ (target 0.80). To score width and misses together we use the interval score of the central 80\% interval \citep{gneiting2007scoring}, a proper scoring rule (lower is better):
\begin{equation}
\mathrm{IS}(\ell, u; y) = (u - \ell) + \tfrac{2}{\alpha}(\ell - y)\,\mathbf{1}[y < \ell] + \tfrac{2}{\alpha}(y - u)\,\mathbf{1}[y > u], \qquad \alpha = 0.2.
\end{equation}
The benchmark is a \emph{no-trend rule} that uses the same information as the model: $0 \pm z_{0.9}\,\sigma_W\sqrt{h}$ with $z_{0.9} = 1.2816$ and $\sigma_W$ the standard deviation of the $W-1$ daily returns in the prompt. To separate where an interval is centered from how wide it is, we also score each model interval \emph{shifted} so that its point forecast is zero, which keeps its width and shape.

\paragraph{Point and directional accuracy.} Against the no-change (random-walk) forecast $\hat y = 0$, we report the out-of-sample $R^2_{\mathrm{OS}} = 1 - \sum(y - \hat y)^2 / \sum y^2$ \citep{campbell2008predicting,welch2008comprehensive}, the skill in mean absolute error, $1 - \mathrm{MAE}/\mathrm{MAE}_{\mathrm{RW}}$, the hit rate of the forecast sign and the \citet{pesaran1992simple} test of directional accuracy, valid for the non-overlapping one-day horizon.

\paragraph{Turning points and phases.} The turning-point lag is the number of trading days from a market peak until the 5-day moving average of the model's 5-day forecast return first turns negative. We also report the share of days on which that signal is negative in rising and in drawdown phases.

\paragraph{Framing contrasts.} The effect of a framing change on $\beta$ is estimated from the paired daily difference of forecasts, $\hat y^{B}_{d,1} - \hat y^{A}_{d,1}$, regressed on $r_d$ and $g_d$. For each model we average the paired differences over the three windows before the regression, which gives one series per model and contrast. The same pairing is used for coverage. $p$-values are Holm-adjusted \citep{holm1979simple} across the five models and two contrasts.

\paragraph{Trading rules.} An exploratory rule goes long the index for one day when the one-day point forecast is above the close and short when it is below, with the position taken at the close the forecast conditions on. We compare it with buy-and-hold on the same days and with one-day momentum and reversal rules (the sign of $r_d$ and its negative; cf.\ \citealp{moskowitz2012tsmom}). We report the annualized return and Sharpe ratio, the annualized excess return over buy-and-hold with its $t$-statistic, the Sharpe ratio after a cost of 5 basis points per unit of position change, and the Sharpe ratio when execution is delayed by one day. With 15 rules per framing, we use a Bonferroni threshold.

\paragraph{Inference.} All regressions and mean tests use \citet{newey1987simple} standard errors with $\max(h, 5)$ lags, which allow for the overlap of multi-day returns and for volatility clustering. Score comparisons are \citet{diebold1995comparing} tests on daily score differences (samples averaged within a day) with the same errors. Before the main run we specified three primary measures: the trend coefficient, the decay of the lag weights with its elasticity, and 80\% coverage. Window effects, interval scores, accuracy, phases, framing contrasts and trading are exploratory.

\section{Results}\label{sec:results}

\subsection{LLM forecasts extrapolate the latest return}\label{sec:trend}

\begin{table}[t]
\centering
\caption{Trend coefficient $\beta$ at the one-day horizon: the forecast return regressed on the latest daily return, controlling for the gap to the 200-day moving average (eq.~\ref{eq:beta}). The last rows give the same regression on realized returns (Newey--West standard error in parentheses) and the median over the 15 cells of each window. $^{*}$ and $^{**}$: $|z| > 1.96$ and $2.58$ (Newey--West, 5 lags).}
\label{tab:beta}
\small
\begin{tabular}{@{}llrrr@{}}
\toprule
Model & Framing & $W=5$ & $W=20$ & $W=60$ \\
\midrule
GPT-5 mini & masked & 0.197$^{**}$ & 0.028$^{**}$ & 0.019 \\
 & named & 0.203$^{**}$ & 0.035$^{**}$ & $-$0.033 \\
 & news & 0.122$^{*}$ & $-$0.008 & $-$0.106$^{**}$ \\
\addlinespace[2pt]
Gemini 2.5 Flash & masked & 0.242$^{**}$ & 0.061$^{**}$ & 0.037$^{**}$ \\
 & named & 0.202$^{**}$ & 0.073$^{**}$ & 0.068$^{**}$ \\
 & news & 0.255$^{**}$ & 0.118$^{**}$ & 0.087$^{**}$ \\
\addlinespace[2pt]
Qwen3-235B Instruct & masked & 0.135$^{**}$ & 0.097$^{**}$ & 0.091$^{**}$ \\
 & named & 0.163$^{**}$ & 0.085$^{**}$ & 0.077$^{**}$ \\
 & news & 0.321$^{**}$ & 0.190$^{**}$ & 0.230$^{**}$ \\
\addlinespace[2pt]
DeepSeek-V3.1 & masked & 0.183$^{**}$ & 0.087$^{**}$ & 0.093$^{**}$ \\
 & named & 0.078$^{**}$ & 0.054$^{**}$ & 0.047$^{**}$ \\
 & news & 0.045 & 0.070$^{**}$ & $-$0.009 \\
\addlinespace[2pt]
GLM-4.5-Air & masked & 0.249$^{**}$ & 0.082$^{*}$ & 0.079$^{**}$ \\
 & named & 0.186$^{**}$ & 0.160$^{**}$ & 0.105$^{**}$ \\
 & news & 0.181$^{**}$ & 0.092$^{**}$ & 0.131$^{**}$ \\
\midrule
Realized NDX & & \multicolumn{3}{c}{$-$0.083 (0.068)} \\
Median over cells & & 0.186 & 0.082 & 0.077 \\
\bottomrule
\end{tabular}

\end{table}

\begin{figure}[t]
\centering
\begin{subfigure}[t]{0.49\textwidth}
\centering
\includegraphics[width=\linewidth]{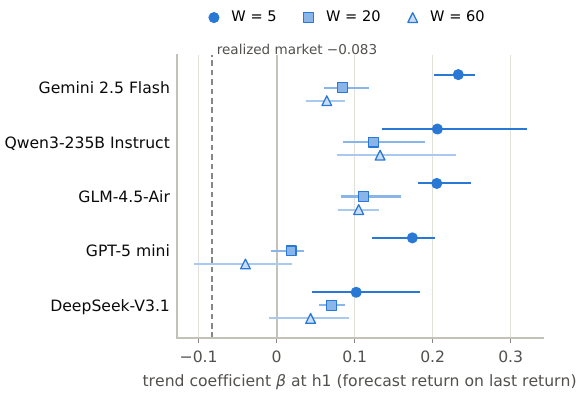}
\caption{Trend coefficient $\beta$ at $h=1$.}
\label{fig:beta}
\end{subfigure}\hfill
\begin{subfigure}[t]{0.49\textwidth}
\centering
\includegraphics[width=\linewidth]{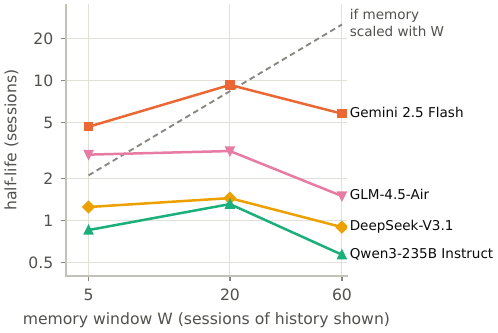}
\caption{Half-life of the lag weights against $W$.}
\label{fig:halflife}
\end{subfigure}
\caption{(a) Points are means over the three framings and bars span the framings; the dashed line is the realized coefficient. (b) Median half-life over framings, log--log axes; the dashed line is a half-life proportional to $W$ (elasticity 1). GPT-5 mini is omitted because its $W=5$ fits are censored.}
\label{fig:beta-hl}
\end{figure}

All five models extrapolate (Table~\ref{tab:beta}, Figure~\ref{fig:beta}). At $h=1$, $\beta$ is positive in 41 of 45 cells and significantly so in 39, whereas the realized coefficient is $-0.083$ (SE 0.068). The index showed no reliable continuation over this period, so the forecasts loaded on a pattern that was not in the data. The forecast-error regression \eqref{eq:error} rejects rational expectations in the same direction: $\beta^e$ is positive in 44 of 45 cells at $h=1$, significantly so in 34, 29 and 17 cells at $h = 1$, 5 and 21, and never significantly negative. Consistently, the Mincer--Zarnowitz slope is below one in every cell and significantly so in 42 of 45 at $h=1$, with a median of $-0.15$: forecast variation is mostly noise relative to the outcomes.

The window shapes extrapolation more than the model does. The median $\beta$ falls from 0.19 at $W=5$ to 0.08 at $W=20$ and $W=60$, and in 14 of the 15 model--framing pairs $\beta$ is largest at $W=5$. Pooling horizons, only 4 of 45 fits at $W=5$ are statistically consistent with the realized coefficient ($|z| < 1.96$ in eq.~\ref{eq:error}), against 21 at $W=20$ and 30 at $W=60$. With a five-day window, extrapolation compounds with the horizon: the median $\beta$ is 0.19 at $h=1$, 0.80 at $h=5$ and 2.26 at $h=21$, so a 1\% up day raises the 21-day forecast by about 2.3\%. The realized coefficients at those horizons are $-0.03$ (SE 0.14) and 0.39 (SE 0.37).

GPT-5 mini depends most on the window. It extrapolates as much as any model at $W=5$ ($\beta \approx 0.20$), barely at $W=20$, and not at all at $W=60$, where its \cond{news} cell is the only one with a significantly negative $\beta$ ($-0.106$). The estimates are stable over time: splitting the sample in half, the median $\beta$ at $W=5$ is 0.21 in the first half and 0.18 in the second, and 0.08 at $W=20$ in both (Appendix~\ref{app:robust}).

\subsection{Memory is short and fixed in trading days}\label{sec:memory}

\begin{figure}[t]
\centering
\includegraphics[width=\textwidth]{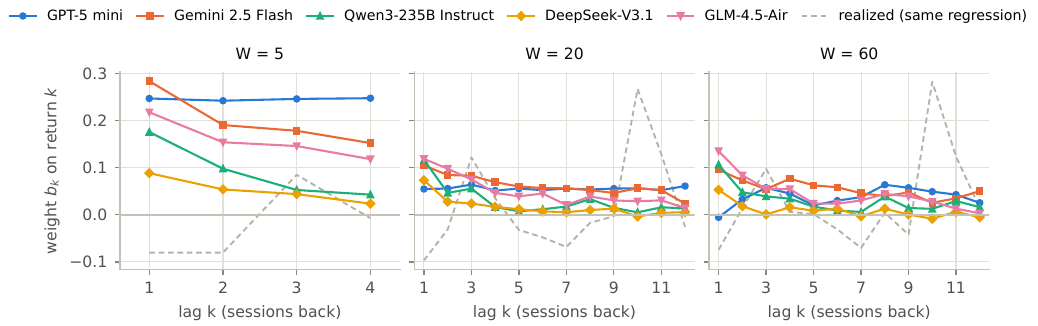}
\caption{Weights $b_k$ on the return $k$ sessions back, from regressing the one-day forecast return on all visible returns (median over framings; first 12 lags shown). The gray dashed line is the same regression on realized returns.}
\label{fig:lags}
\end{figure}

The weights fall off within two or three sessions (Figure~\ref{fig:lags}). Among the 41 cells whose decay fit is not censored, the median half-life is 1.8 trading days and 31 are at or below five days (Table~\ref{tab:memory}). The realized weights, from the same regression on outcomes, are small and noisy, with no comparable structure.

\begin{table}[t]
\centering
\caption{Lag-weight decay at $h=1$. $\lambda_1$ is the weight on the latest return and $t_{1/2}$ the half-life of the geometric decay; ``c'' marks a fit censored at a bound of $\lambda_2$. The elasticity $\varepsilon$ is the slope of $\ln t_{1/2}$ on $\ln W$, reported only when no window is censored. Medians of $t_{1/2}$ exclude censored fits.}
\label{tab:memory}
\small
\begin{tabular}{@{}llrrrrrrr@{}}
\toprule
 & & \multicolumn{3}{c}{Weight on latest return $\lambda_1$} & \multicolumn{3}{c}{Half-life $t_{1/2}$ (sessions)} & \\
\cmidrule(lr){3-5}\cmidrule(lr){6-8}
Model & Framing & $W=5$ & $20$ & $60$ & $W=5$ & $20$ & $60$ & Elasticity $\varepsilon$ \\
\midrule
GPT-5 mini & masked & 0.25 & 0.06 & 0.05 & c & 160.6 & 22.2 & -- \\
 & named & 0.25 & 0.06 & $-$0.03 & c & 63.3 & c & -- \\
 & news & 0.21 & 0.05 & $-$0.11 & c & 31.4 & 0.3 & -- \\
\addlinespace[2pt]
Gemini 2.5 Flash & masked & 0.28 & 0.09 & 0.07 & 4.9 & 12.4 & 15.5 & 0.47 \\
 & named & 0.23 & 0.09 & 0.06 & 4.7 & 9.3 & 5.8 & 0.10 \\
 & news & 0.28 & 0.12 & 0.10 & 1.5 & 4.6 & 4.0 & 0.42 \\
\addlinespace[2pt]
Qwen3-235B Instruct & masked & 0.15 & 0.11 & 0.10 & 1.7 & 1.8 & 1.0 & $-$0.19 \\
 & named & 0.17 & 0.09 & 0.08 & 0.9 & 1.3 & 0.5 & $-$0.23 \\
 & news & 0.34 & 0.20 & 0.24 & 0.7 & 0.5 & 0.6 & $-$0.10 \\
\addlinespace[2pt]
DeepSeek-V3.1 & masked & 0.20 & 0.10 & 0.10 & 0.9 & 2.1 & 0.9 & 0.01 \\
 & named & 0.09 & 0.06 & 0.05 & 1.8 & 1.4 & 0.6 & $-$0.45 \\
 & news & 0.05 & 0.07 & $-$0.04 & 1.2 & 0.5 & 36.2 & 1.27 \\
\addlinespace[2pt]
GLM-4.5-Air & masked & 0.27 & 0.10 & 0.09 & 2.9 & 4.5 & 5.3 & 0.24 \\
 & named & 0.21 & 0.17 & 0.11 & 3.4 & 2.0 & 1.5 & $-$0.34 \\
 & news & 0.19 & 0.12 & 0.14 & 1.1 & 3.1 & 1.0 & $-$0.02 \\
\midrule
Median & & 0.21 & 0.09 & 0.08 & 1.6 & 3.1 & 1.3 & $-$0.007 \\
\bottomrule
\end{tabular}

\end{table}

The pre-specified elasticity test favors memory fixed in sessions. Across the 12 model--framing pairs where it can be estimated, the median elasticity is $-0.007$ (range $-0.45$ to 1.27), far from the value of one that window-wide weighting would produce (Figure~\ref{fig:halflife}). The one large estimate, DeepSeek-V3.1 with news, rests on a $W=60$ half-life of 36 sessions whose bootstrap interval runs from 0.1 to 42. Gemini 2.5 Flash has the longest memory and stretches partly with the window (elasticities 0.47 and 0.42 in two framings).

What the window changes is the weight on the latest return. The median $\lambda_1$ falls from 0.21 at $W=5$ to 0.09 at $W=20$ and 0.08 at $W=60$. A longer history thus damps the reaction to the latest move without spreading the weight further back. GPT-5 mini is the one model that does use the whole window. At $W=5$ it puts nearly equal weight (0.21--0.25) on each of the four visible returns, so it responds to the five-day change and its decay fit hits the upper bound in all three framings. At $W=20$ its weights fade slowly (half-lives of 31--161 sessions), and at $W=60$ the weight on the latest return is near zero or negative. These are the four censored cells.

\subsection{Intervals are too narrow and centered on the extrapolation}\label{sec:intervals}

\begin{table}[t]
\centering
\caption{Interval calibration and how the intervals are built. Coverage is the share of samples whose 80\% interval contains the outcome (mean over framings and windows). Width is the median $p_{90}-p_{10}$ at $h=1$ in percent of the index. The half-width columns give medians over samples, with the range across windows: the half-width relative to the standard deviation $\sigma_W$ of the returns in the prompt, and its growth from $h=1$ to $h=5$ and $h=21$.}
\label{tab:calibration}
\small
\begin{tabular}{@{}lrrrrrrr@{}}
\toprule
 & \multicolumn{3}{c}{Coverage of 80\% interval} & Width & \multicolumn{3}{c}{Half-width} \\
\cmidrule(lr){2-4}\cmidrule(lr){6-8}
Model & $h=1$ & $h=5$ & $h=21$ & $h=1$ (\%) & $/\,\sigma_W$ & $h5/h1$ & $h21/h1$ \\
\midrule
GPT-5 mini & 74\% & 70\% & 58\% & 3.1 & 1.28--1.31 & 2.24 & 4.58--4.63 \\
Gemini 2.5 Flash & 67\% & 65\% & 60\% & 2.8 & 1.22--1.28 & 2.24--2.29 & 4.93--5.22 \\
Qwen3-235B Instruct & 64\% & 56\% & 51\% & 2.4 & 0.91--1.04 & 1.93--2.00 & 4.00--4.33 \\
DeepSeek-V3.1 & 55\% & 55\% & 58\% & 1.7 & 0.63--0.76 & 2.50--2.61 & 5.78--6.25 \\
GLM-4.5-Air & 66\% & 61\% & 58\% & 2.9 & 1.13--1.27 & 2.23--2.24 & 4.58--4.59 \\
\midrule
Rule $\pm z_{0.9}\,\sigma_W\sqrt{h}$ & & & & & 1.28 & 2.24 & 4.58 \\
\bottomrule
\end{tabular}

\end{table}

\begin{figure}[t]
\centering
\begin{subfigure}[t]{0.49\textwidth}
\centering
\includegraphics[width=\linewidth]{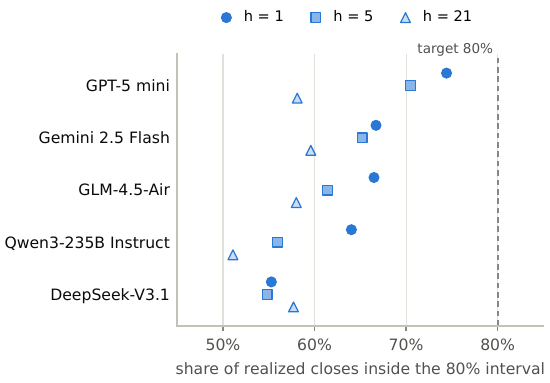}
\caption{Coverage of the 80\% interval.}
\label{fig:coverage}
\end{subfigure}\hfill
\begin{subfigure}[t]{0.49\textwidth}
\centering
\includegraphics[width=\linewidth]{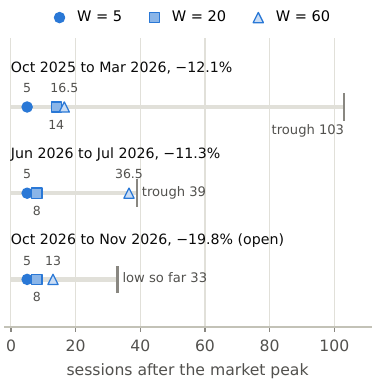}
\caption{Turning-point lag after each peak.}
\label{fig:turning}
\end{subfigure}
\caption{(a) Mean coverage over windows and framings by model and horizon; the dashed line is the 80\% target. (b) Trading days from each market peak until the 5-day average of the 5-day forecast return turns negative, median over models and framings; gray bars run to the trough.}
\label{fig:cov-turn}
\end{figure}

The stated intervals are too narrow (Table~\ref{tab:calibration}, Figure~\ref{fig:coverage}). Median coverage across cells is 67\% at $h=1$, 60\% at $h=5$ and 57\% at $h=21$, and only 5 of 135 cells reach 80\%, all of them GPT-5 mini at $W=60$ with real dates. At $h=1$, mean coverage rises with the window, from 57\% at $W=5$ to 68\% at $W=20$ and 71\% at $W=60$, while the median width stays at 2.8--2.9\% of the index. More history improves coverage by moving the center of the interval, not by widening it.

The intervals look like the output of a rule rather than of a predictive distribution. They are symmetric around the point forecast: the median ratio of the upper to the lower half is 1.00 for every model. The three reasoning-enabled models set the half-width at 1.13--1.31 times $\sigma_W$, the volatility of the returns in the prompt, and scale it by 2.23--2.29 at $h=5$ and 4.58--5.22 at $h=21$; the textbook values for a normal 80\% interval are $z_{0.9} = 1.28$, $\sqrt{5} = 2.24$ and $\sqrt{21} = 4.58$. GPT-5 mini's half-width tracks $\sigma_W$ with a rank correlation of 0.99 at $W=5$. Qwen3, without reasoning, approximates the rule; DeepSeek-V3.1, with reasoning off, gives intervals about half as wide and is the least calibrated model. Even a correctly computed rule undercovers here. A volatility estimated from four or nineteen returns is noisy and often low, and the interval is centered on the extrapolated point. With the realized daily volatility of 1.40\%, a calibrated one-day half-width would be about 1.8\%, wider than every model's median.

\begin{table}[t]
\centering
\caption{Forecast evaluation by horizon and window (15 model--framing cells each). $R^2_{\mathrm{OS}}$: median out-of-sample $R^2$ against the no-change forecast. Interval score ratio: median of the model's interval score over that of the no-trend rule $0 \pm z_{0.9}\sigma_W\sqrt{h}$. ``DM worse'': cells significantly worse than the benchmark (Diebold--Mariano, $z > 1.96$); no cell is significantly better on either measure. Coverage: medians for the model interval, the same interval shifted to a zero point forecast, and the rule.}
\label{tab:scores}
\small
\begin{tabular}{@{}rrrrrrrrr@{}}
\toprule
 & & \multicolumn{2}{c}{Point forecast} & \multicolumn{2}{c}{Interval score} & \multicolumn{3}{c}{Coverage} \\
\cmidrule(lr){3-4}\cmidrule(lr){5-6}\cmidrule(lr){7-9}
$h$ & $W$ & $R^2_{\mathrm{OS}}$ & DM worse & ratio & DM worse & model & shifted & rule \\
\midrule
1 & 5 & $-$0.20 & 15/15 & 1.14 & 14/15 & 60\% & 66\% & 69\% \\
 & 20 & $-$0.06 & 6/15 & 1.10 & 14/15 & 72\% & 73\% & 79\% \\
 & 60 & $-$0.06 & 6/15 & 1.08 & 11/15 & 72\% & 73\% & 79\% \\
\addlinespace[2pt]
5 & 5 & $-$0.66 & 15/15 & 1.41 & 14/15 & 57\% & 64\% & 68\% \\
 & 20 & $-$0.25 & 13/15 & 1.26 & 14/15 & 65\% & 72\% & 75\% \\
 & 60 & $-$0.17 & 6/15 & 1.21 & 15/15 & 68\% & 71\% & 77\% \\
\addlinespace[2pt]
21 & 5 & $-$1.32 & 10/15 & 1.85 & 10/15 & 47\% & 69\% & 71\% \\
 & 20 & $-$0.60 & 10/15 & 1.31 & 10/15 & 61\% & 72\% & 74\% \\
 & 60 & $-$0.42 & 9/15 & 1.19 & 8/15 & 66\% & 76\% & 77\% \\
\bottomrule
\end{tabular}

\end{table}

Centering is what costs the most. On the interval score, no cell beats the no-trend rule at any horizon (Table~\ref{tab:scores}): the median ratio of model to rule scores is 1.12, 1.23 and 1.29 at the three horizons, and 39, 43 and 28 of the 45 cells are significantly worse. Shifting the models' own intervals to a zero point forecast raises median coverage at $h=21$ from 57\% to 70\%, close to the rule's 74\%, and the number of significantly worse cells at that horizon falls from 28 to 5. At short horizons the shifted intervals still trail the rule, so width and shape also matter there.

\subsection{No predictive or trading edge}\label{sec:accuracy}

\begin{table}[t]
\centering
\caption{One-day point and directional accuracy by model (medians over the nine framing--window cells). MAE skill and $R^2_{\mathrm{OS}}$ are relative to the no-change forecast; PT $z$ is the \citet{pesaran1992simple} statistic; MZ slope is the Mincer--Zarnowitz slope of realized on forecast returns; IS ratio is the interval score relative to the no-trend rule.}
\label{tab:evalmodel}
\small
\begin{tabular}{@{}lrrrrrr@{}}
\toprule
Model & MAE skill & $R^2_{\mathrm{OS}}$ & Hit rate & PT $z$ & MZ slope & IS ratio \\
\midrule
GPT-5 mini & $-$1.6\% & $-$0.054 & 51.3\% & 0.24 & $-$0.12 & 1.05 \\
Gemini 2.5 Flash & $-$3.4\% & $-$0.103 & 52.3\% & 0.42 & $-$0.27 & 1.10 \\
Qwen3-235B Instruct & $-$3.6\% & $-$0.066 & 52.3\% & $-$0.31 & $-$0.15 & 1.10 \\
DeepSeek-V3.1 & $-$2.5\% & $-$0.063 & 50.7\% & $-$0.96 & $-$0.46 & 1.23 \\
GLM-4.5-Air & $-$5.9\% & $-$0.118 & 51.9\% & 0.09 & $-$0.05 & 1.15 \\
\bottomrule
\end{tabular}

\end{table}

The point forecasts carry no usable information about the next close (Table~\ref{tab:evalmodel}). The no-change forecast has a lower mean absolute error in 43 of 45 cells at $h=1$ and $h=5$ and in all 45 at $h=21$; the two exceptions, both GPT-5 mini, are better by at most 1.3\%. $R^2_{\mathrm{OS}}$ is negative in 43 of 45 cells at $h=1$ (median $-0.08$) and in every cell at longer horizons (medians $-0.26$ and $-0.54$), and Diebold--Mariano tests find no cell significantly better than the no-change forecast in squared error and 27, 34 and 29 cells significantly worse. The median one-day hit rate is 51.6\%; no cell's directional accuracy is significantly positive by the Pesaran--Timmermann test, and one is significantly negative.

\begin{table}[t]
\centering
\caption{Long--short rules on the sign of the one-day forecast, \cond{news} framing, September 2, 2025 -- November 24, 2026 (310 days; 301--307 for DeepSeek-V3.1). Excess is the annualized mean of the daily return minus buy-and-hold on the same days, with its Newey--West $t$. The last two columns give the Sharpe ratio after 5 bp per unit of position change and with execution delayed one day. The benchmarks at the bottom use the sign of the latest return.}
\label{tab:trading}
\small
\begin{tabular}{@{}lrrrrrrrr@{}}
\toprule
 & & Ann. & Ann. & & \multicolumn{2}{c}{Excess over B\&H} & \multicolumn{2}{c}{Sharpe ratio} \\
\cmidrule(lr){6-7}\cmidrule(lr){8-9}
Rule & $W$ & return & vol. & Sharpe & ann. & $t$ & 5 bp cost & 1-day lag \\
\midrule
GPT-5 mini & 20 & 17.4\% & 21.8\% & 0.85 & 6.2\% & 0.24 & 0.55 & 0.12 \\
GPT-5 mini & 5 & 16.4\% & 22.1\% & 0.80 & 5.4\% & 0.25 & 0.54 & 0.46 \\
Qwen3-235B Instruct & 20 & 15.2\% & 22.1\% & 0.75 & 4.3\% & 0.20 & 0.36 & $-$0.57 \\
Qwen3-235B Instruct & 5 & 10.3\% & 21.7\% & 0.56 & $-$0.2\% & $-$0.01 & 0.17 & 0.58 \\
GLM-4.5-Air & 5 & 10.3\% & 22.2\% & 0.55 & 0.0\% & 0.00 & 0.18 & $-$1.08 \\
Gemini 2.5 Flash & 20 & 9.3\% & 22.0\% & 0.51 & $-$1.0\% & $-$0.04 & 0.15 & $-$0.48 \\
GPT-5 mini & 60 & 8.1\% & 21.0\% & 0.47 & $-$2.3\% & $-$0.11 & 0.14 & 0.61 \\
GLM-4.5-Air & 60 & 6.0\% & 22.2\% & 0.37 & $-$4.0\% & $-$0.19 & $-$0.01 & $-$0.91 \\
Qwen3-235B Instruct & 60 & 4.5\% & 22.0\% & 0.31 & $-$5.5\% & $-$0.25 & $-$0.08 & 1.04 \\
Gemini 2.5 Flash & 60 & 0.0\% & 22.0\% & 0.11 & $-$9.9\% & $-$0.48 & $-$0.12 & 0.71 \\
DeepSeek-V3.1 & 5 & $-$4.3\% & 22.2\% & $-$0.09 & $-$13.2\% & $-$0.55 & $-$0.53 & $-$0.74 \\
Gemini 2.5 Flash & 5 & $-$11.0\% & 22.1\% & $-$0.41 & $-$21.4\% & $-$0.97 & $-$0.78 & 0.78 \\
GLM-4.5-Air & 20 & $-$18.4\% & 22.2\% & $-$0.80 & $-$30.1\% & $-$1.16 & $-$1.21 & $-$0.42 \\
DeepSeek-V3.1 & 20 & $-$19.8\% & 22.2\% & $-$0.89 & $-$35.4\% & $-$1.48 & $-$1.25 & 1.05 \\
DeepSeek-V3.1 & 60 & $-$23.9\% & 22.4\% & $-$1.10 & $-$37.3\% & $-$1.69 & $-$1.40 & $-$0.37 \\
\midrule
Buy and hold &  & 10.3\% & 22.2\% & 0.55 & -- & -- & 0.55 & 0.53 \\
Sign of last return &  & 3.9\% & 22.2\% & 0.28 & $-$6.0\% & $-$0.26 & $-$0.27 & $-$0.63 \\
Minus sign of last return &  & $-$8.3\% & 22.2\% & $-$0.28 & $-$18.5\% & $-$0.71 & $-$0.83 & 0.63 \\
\bottomrule
\end{tabular}

\end{table}

Trading on the forecasts does not beat holding the index (Table~\ref{tab:trading}; equity curves in Appendix~\ref{app:trading}). Over the same days, buy-and-hold returned 10.3\% a year with a Sharpe ratio of 0.55. In the \cond{news} framing, the framing closest to how an investor would use these models, the best rule (GPT-5 mini, $W=20$) returned 17.4\% with a Sharpe ratio of 0.85, but its excess return over buy-and-hold has $t = 0.24$. No rule's excess return is significant even before a Bonferroni adjustment (smallest $p = 0.09$). After a 5 bp cost, the best Sharpe ratio (0.55) equals buy-and-hold's; with execution delayed by one day, the ranking reshuffles and the best rule's Sharpe ratio drops to 0.12. The worst rule, DeepSeek-V3.1 at $W=60$, lost 23.9\% a year. Across all 45 rules, 13 have a higher Sharpe ratio than buy-and-hold and the only significant excess return is negative (DeepSeek-V3.1, \cond{named}, $W=20$, $t = -2.41$), which a Bonferroni threshold would not flag. Over 310 days, these differences are within sampling error \citep{lo2002statistics,harvey2016cross}.

\subsection{Window length trades early turns against overreaction}\label{sec:turning}

Short windows turn bearish soon after a peak; long windows turn late (Figure~\ref{fig:turning}). Pooling models, framings and the three drawdowns, the median turning-point lag is 5 trading days at $W=5$, 9 at $W=20$ and 21 at $W=60$. At $W=5$ and $W=20$, every cell turned before the trough. At $W=60$, two cells turned only after the trough and four had not turned when the sample ended (Qwen3 in \cond{named} after all three peaks, and GPT-5 mini in \cond{news} after the third).

An early turn is useful only if the signal is not bearish all the time. Computed on rising-phase and drawdown-phase days, the share of bearish signals separates two behaviors. Trend followers are bearish mostly in drawdowns: GPT-5 mini at $W=5$ with news is bearish on 24\% of rising days and 61\% of drawdown days. Contrarians are bearish mostly in rallies: DeepSeek-V3.1 at $W=20$ with news is bearish on 60\% of rising days and 27\% of drawdown days. Without news, the same DeepSeek cell is a trend follower (12\% and 35\% masked). Its zero turning-point lag with news therefore reflects a bearish lean through the rally, not foresight. Short windows thus trade an early warning for a noisier signal that reacts to every short streak in both directions; long windows damp the noise at the cost of turning near the trough.

\subsection{Framing and news}\label{sec:framing}

\begin{table}[t]
\centering
\caption{Framing contrasts at $h=1$. Changes in $\beta$ come from paired daily forecast differences averaged over the three windows and regressed on the latest return (Newey--West $z$ in parentheses); $p$-values are Holm-adjusted across the ten model--contrast tests. Coverage columns compare \cond{named} with \cond{news}, with the $z$ of the paired difference.}
\label{tab:framing}
\small
\begin{tabular}{@{}lrrrrrrr@{}}
\toprule
 & \multicolumn{2}{c}{$\Delta\beta$ masked$\to$named} & \multicolumn{2}{c}{$\Delta\beta$ named$\to$news} & \multicolumn{3}{c}{Coverage $h=1$} \\
\cmidrule(lr){2-3}\cmidrule(lr){4-5}\cmidrule(lr){6-8}
Model & change ($z$) & Holm $p$ & change ($z$) & Holm $p$ & named & news & $z$ \\
\midrule
GPT-5 mini & $-$0.013 ($-$2.3) & 0.141 & $-$0.065 ($-$2.7) & 0.055 & 75\% & 77\% & 3.0 \\
Gemini 2.5 Flash & +0.001 (0.1) & 1.000 & +0.039 (4.0) & 0.001 & 69\% & 59\% & $-$8.4 \\
Qwen3-235B Instruct & +0.001 (0.1) & 1.000 & +0.139 (5.8) & 0.000 & 61\% & 69\% & 5.4 \\
DeepSeek-V3.1 & $-$0.062 ($-$6.5) & 0.000 & $-$0.024 ($-$1.6) & 0.567 & 47\% & 74\% & 16.6 \\
GLM-4.5-Air & +0.014 (1.1) & 1.000 & $-$0.016 ($-$0.7) & 1.000 & 68\% & 62\% & $-$3.8 \\
\bottomrule
\end{tabular}

\end{table}

Naming the asset changes little, while news moves models in different directions (Table~\ref{tab:framing}). Paired by model and window, the median change in $\beta$ is $-0.012$ from \cond{masked} to \cond{named} and $+0.016$ from \cond{named} to \cond{news}. The one large labeling effect is DeepSeek-V3.1, whose $\beta$ falls by 0.062 ($z = -6.5$) when it sees the real index. News raises $\beta$ for Qwen3 (+0.139) and Gemini 2.5 Flash (+0.039), both significant after Holm adjustment, and lowers it for GPT-5 mini ($-0.065$, Holm $p = 0.055$). News changes interval coverage significantly for every model, but not in a common direction: DeepSeek-V3.1's coverage rises from 47\% to 74\%, while Gemini's falls from 69\% to 59\%. DeepSeek's better coverage with news did not improve its directional calls, which were the worst in the trading test; calibration and direction are separate properties.

How the models use the tools differs more than their forecasts do (Appendix Table~\ref{tab:tools}). GPT-5 mini almost always made only the forced first search and almost never opened an article; Gemini 2.5 Flash rarely went further; Qwen3 and DeepSeek-V3.1 searched two to three times per forecast and read 3.2 and 1.8 items on average. GLM-4.5-Air's forced first search failed in all 930 of its \cond{news} forecasts because its host returned the model's text in place of the search arguments; GLM then searched on its own, but the failed call used one of its six. Queries turned negative in drawdowns: 5.4\% of queries contained a word from a negative-market lexicon on drawdown days, against 1.1\% on other days, with the same pattern for every model. The most frequent query terms were macro rather than stock-specific (Nasdaq, market, outlook, interest rates, Federal Reserve, inflation, earnings). Because news content was not randomized and the archive's publisher mix changes over the window, these differences are descriptive.

\section{Discussion}\label{sec:discussion}

\paragraph{LLMs as extrapolators.}
The forecasts reproduce, in direction, the extrapolative expectations found in investor surveys and crowd forecasts \citep{greenwood2014expectations,da2021extrapolative} and in LLM expectations elicited from historical news \citep{bybee2023surveying,chen2024chatgpt}, but they do so on data the models cannot have seen. The forecast-error regressions put the result on the scale used for human and professional expectations: errors are predictable from the latest return, as in the overreaction evidence of \citet{bordalo2020overreaction} and \citet{afrouzi2023overreaction}. The time scale differs, though. Survey- and crowd-based studies measure extrapolation from returns over weeks to a year, while these models react mainly to the last two daily returns, even when shown a quarter of history. A model used as a simulated investor will thus inherit an extrapolative bias whose speed is set by the prompt more than by any calibrated belief about persistence. Researchers who use LLMs as survey respondents or trading agents \citep{horton2023homo,lopezlira2025trade} should measure this property before reading the agents' behavior as economically meaningful.

\paragraph{More context is not longer memory.}
With a fixed half-life near two sessions, a longer price history changes the forecast mainly by diluting the weight on the latest return. This has two consequences for anyone prompting an LLM with market data. Longer windows reduce overreaction and improve coverage, but they also delay the reaction to genuine turning points; the window is a speed--noise trade-off chosen by the user, not by the model. And because the models react to a few recent sessions, short-horizon streaks dominate their outlook regardless of the longer history shown. This is consistent with the recency effects documented for LLM contexts \citep{zhao2021calibrate,liu2024lost}, although our design measures behavior, not attention.

\paragraph{Well-formed but misplaced intervals.}
The intervals are not arbitrary: the reasoning-enabled models apparently compute a sample volatility and apply the normal-quantile, square-root-of-time rule. Their failure is mostly one of centering, since they place the interval around an extrapolated point that the data do not support, and partly one of estimation, since a four-return volatility is too noisy. This suggests simple fixes: recentering the stated interval at zero recovers most of the coverage at the monthly horizon, and conformal recalibration on past errors would adjust the width \citep{angelopoulos2023conformal}. The pattern also explains why intervals and direction come apart under news for DeepSeek-V3.1: a model can widen its intervals without improving where it points.

\paragraph{What this means for evaluation.}
Forecasting benchmarks for LLMs have moved toward questions that resolve after the training cutoff \citep{halawi2024approaching,karger2025forecastbench}. Market data allow the same discipline at daily frequency, at low cost and with exact outcomes. Our harness shows what such a test needs in practice: a release gate rather than a stated cutoff, a point-in-time view from which both prompt and tools are built, a scramble test that fails when the gate leaks, pinned inference providers, and request-level logs. In our sample, no configuration produced forecasts better than a random walk or trading returns better than holding the index \citep{fama1970efficient}. Without a prospective design, a backtest on memorized data could easily have suggested otherwise.

\section{Limitations}\label{sec:limits}

\begin{itemize}
\item \textbf{One index, one path.} The test covers one upward-drifting index over 15 months with three drawdowns. Effects that depend on the sign of recent returns, the trading results and the phase comparisons may be specific to this path. With overlapping 21-day returns, the window holds only about 14 independent monthly outcomes, so long-horizon tests and the trading backtest have little power.
\item \textbf{Budget-tier models, non-orthogonal design.} The five models are each lab's smaller model. Model family, reasoning mode and inference provider are not crossed, so differences between models cannot be attributed to any one of them. \cond{news} has one sample per day against three in the other framings.
\item \textbf{Provider-side changes.} Pinned providers and quantizations make the run reproducible in principle, but a provider's model alias does not guarantee unchanged weights, and the leakage probe for Gemini 2.5 Flash is inconclusive on its own (Section~\ref{sec:lookahead}).
\item \textbf{News archive and tools.} The archive holds headlines and summaries rather than full articles, its publisher mix changes over time, and one model's forced search failed throughout. The forced first search guarantees exposure to news but makes the tool interface part of the treatment. Differences between \cond{named} and \cond{news} are not causal effects of randomized content.
\item \textbf{Trading assumptions.} The rules trade at the close the forecast conditions on, which is optimistic, and include only a simple cost; the delayed-execution variant shows how sensitive the rankings are.
\item \textbf{Data sharing.} The code, prompts and analysis outputs are public, but the full request logs embed licensed news text and are not; the summary tables and a script that re-downloads the exact price series allow the analyses to be checked.
\end{itemize}

\section{Conclusion}\label{sec:conclusion}

Tested prospectively on a market path they could not have memorized, five LLMs formed expectations by extrapolating the last few daily returns, with a memory of about two trading days that did not grow when they were shown more history. Their intervals followed a textbook volatility rule but were centered on the extrapolation, so they covered far less than their nominal 80\%. The history window set the trade-off between overreaction and late turns. Naming the asset mattered little and news mattered in model-specific ways. No configuration beat a random walk in accuracy or buy-and-hold in trading. Extending the protocol to other assets, falling markets, flagship models and human forecasters given the same interface would show how general these patterns are.

\section*{Code and data availability}
The forecasting harness, prompts, analysis code and all tables and figures in this paper are available at \coderepo. Prices come from FRED; the repository includes a script that downloads the exact series used (closes through November 24, 2026) rather than redistributing it. The news archive and full request logs contain licensed news text and are not redistributed; the repository documents how to rebuild the archive from the Massive API.

\section*{Acknowledgments}
The author used Claude (Anthropic) to help write the experiment harness and analysis code and to edit the manuscript, and Codex (OpenAI) to draft an earlier version of the text. The author reviewed all code, results and text and is responsible for the content.

\bibliographystyle{plainnat}
\bibliography{references}

@misc{lopezlira2023chatgpt,
  author       = {Lopez-Lira, Alejandro and Tang, Yuehua},
  title        = {Can {ChatGPT} Forecast Stock Price Movements? {R}eturn Predictability and Large Language Models},
  year         = {2023},
  eprint       = {2304.07619},
  archiveprefix = {arXiv},
  primaryclass = {q-fin.ST}
}

@misc{chen2024chatgpt,
  author       = {Chen, Shuaiyu and Green, T. Clifton and Gulen, Huseyin and Zhou, Dexin},
  title        = {What Does {ChatGPT} Make of Historical Stock Returns? {E}xtrapolation and Miscalibration in {LLM} Stock Return Forecasts},
  year         = {2024},
  eprint       = {2409.11540},
  archiveprefix = {arXiv}
}

@misc{bybee2023surveying,
  author       = {Bybee, J. Leland},
  title        = {Surveying Generative {AI}'s Economic Expectations},
  year         = {2023},
  eprint       = {2305.02823},
  archiveprefix = {arXiv}
}

@article{fariaecastro2024ai,
  author  = {{Faria-e-Castro}, Miguel and Leibovici, Fernando},
  title   = {Artificial Intelligence and Inflation Forecasts},
  journal = {Federal Reserve Bank of St. Louis Review},
  volume  = {106},
  number  = {12},
  year    = {2024},
  doi     = {10.20955/r.2024.12}
}

@techreport{horton2023homo,
  author      = {Horton, John J. and Filippas, Apostolos and Manning, Benjamin S.},
  title       = {Large Language Models as Simulated Economic Agents: What Can We Learn from {Homo Silicus}?},
  institution = {National Bureau of Economic Research},
  type        = {Working Paper},
  number      = {31122},
  year        = {2023},
  doi         = {10.3386/w31122}
}

@misc{lopezlira2025trade,
  author       = {Lopez-Lira, Alejandro},
  title        = {Can Large Language Models Trade? {T}esting Financial Theories with {LLM} Agents in Market Simulations},
  year         = {2025},
  eprint       = {2504.10789},
  archiveprefix = {arXiv}
}

@misc{li2025finsaber,
  author       = {Li, Weixian Waylon and Kim, Hyeonjun and Cucuringu, Mihai and Ma, Tiejun},
  title        = {Can {LLM}-based Financial Investing Strategies Outperform the Market in Long Run?},
  year         = {2025},
  eprint       = {2505.07078},
  archiveprefix = {arXiv}
}

@misc{glasserman2023lookahead,
  author       = {Glasserman, Paul and Lin, Caden},
  title        = {Assessing Look-Ahead Bias in Stock Return Predictions Generated by {GPT} Sentiment Analysis},
  year         = {2023},
  eprint       = {2309.17322},
  archiveprefix = {arXiv}
}

@unpublished{sarkar2024lookahead,
  author = {Sarkar, Suproteem K. and Vafa, Keyon},
  title  = {Lookahead Bias in Pretrained Language Models},
  note   = {Working paper},
  year   = {2024}
}

@misc{lopezlira2025memorization,
  author       = {Lopez-Lira, Alejandro and Tang, Yuehua and Zhu, Mingyin},
  title        = {The Memorization Problem: Can We Trust {LLMs}' Economic Forecasts?},
  year         = {2025},
  eprint       = {2504.14765},
  archiveprefix = {arXiv}
}

@misc{he2025chronologically,
  author       = {He, Songrun and Lv, Linying and Manela, Asaf and Wu, Jimmy},
  title        = {Chronologically Consistent Large Language Models},
  year         = {2025},
  eprint       = {2502.21206},
  archiveprefix = {arXiv}
}

@misc{gao2025detecting,
  author       = {Gao, Zhenyu and Jiang, Wenxi and Yan, Yutong},
  title        = {Detecting Lookahead Bias in {LLM} Forecasts},
  year         = {2025},
  eprint       = {2512.23847},
  archiveprefix = {arXiv}
}

@inproceedings{drinkall2024timemachine,
  author    = {Drinkall, Felix and Rahimikia, Eghbal and Pierrehumbert, Janet B. and Zohren, Stefan},
  title     = {Time Machine {GPT}},
  booktitle = {Findings of the Association for Computational Linguistics: NAACL 2024},
  year      = {2024}
}

@inproceedings{halawi2024approaching,
  author    = {Halawi, Danny and Zhang, Fred and Yueh-Han, Chen and Steinhardt, Jacob},
  title     = {Approaching Human-Level Forecasting with Language Models},
  booktitle = {Advances in Neural Information Processing Systems},
  volume    = {37},
  year      = {2024}
}

@inproceedings{karger2025forecastbench,
  author    = {Karger, Ezra and Bastani, Houtan and Yueh-Han, Chen and Jacobs, Zachary and Halawi, Danny and Zhang, Fred and Tetlock, Philip E.},
  title     = {{ForecastBench}: A Dynamic Benchmark of {AI} Forecasting Capabilities},
  booktitle = {International Conference on Learning Representations},
  year      = {2025}
}

@inproceedings{gruver2023llmtime,
  author    = {Gruver, Nate and Finzi, Marc and Qiu, Shikai and Wilson, Andrew Gordon},
  title     = {Large Language Models Are Zero-Shot Time Series Forecasters},
  booktitle = {Advances in Neural Information Processing Systems},
  volume    = {36},
  year      = {2023}
}

@inproceedings{tan2024useful,
  author    = {Tan, Mingtian and Merrill, Mike A. and Gupta, Vinayak and Althoff, Tim and Hartvigsen, Thomas},
  title     = {Are Language Models Actually Useful for Time Series Forecasting?},
  booktitle = {Advances in Neural Information Processing Systems},
  volume    = {37},
  year      = {2024}
}

@article{ansari2024chronos,
  author  = {Ansari, Abdul Fatir and Stella, Lorenzo and Turkmen, Caner and Zhang, Xiyuan and Mercado, Pedro and Shen, Huibin and Shchur, Oleksandr and Rangapuram, Syama Sundar and Pineda Arango, Sebastian and Kapoor, Shubham and Zschiegner, Jasper and Maddix, Danielle C. and Wang, Hao and Mahoney, Michael W. and Torkkola, Kari and Wilson, Andrew Gordon and Bohlke-Schneider, Michael and Wang, Yuyang},
  title   = {Chronos: Learning the Language of Time Series},
  journal = {Transactions on Machine Learning Research},
  year    = {2024}
}

@inproceedings{zhao2021calibrate,
  author    = {Zhao, Zihao and Wallace, Eric and Feng, Shi and Klein, Dan and Singh, Sameer},
  title     = {Calibrate Before Use: Improving Few-Shot Performance of Language Models},
  booktitle = {Proceedings of the 38th International Conference on Machine Learning},
  series    = {Proceedings of Machine Learning Research},
  volume    = {139},
  pages     = {12697--12706},
  year      = {2021}
}

@article{liu2024lost,
  author  = {Liu, Nelson F. and Lin, Kevin and Hewitt, John and Paranjape, Ashwin and Bevilacqua, Michele and Petroni, Fabio and Liang, Percy},
  title   = {Lost in the Middle: How Language Models Use Long Contexts},
  journal = {Transactions of the Association for Computational Linguistics},
  volume  = {12},
  pages   = {157--173},
  year    = {2024}
}

@inproceedings{xiong2024uncertainty,
  author    = {Xiong, Miao and Hu, Zhiyuan and Lu, Xinyang and Li, Yifei and Fu, Jie and He, Junxian and Hooi, Bryan},
  title     = {Can {LLMs} Express Their Uncertainty? {A}n Empirical Evaluation of Confidence Elicitation in {LLMs}},
  booktitle = {International Conference on Learning Representations},
  year      = {2024}
}

@inproceedings{tian2023justask,
  author    = {Tian, Katherine and Mitchell, Eric and Zhou, Allan and Sharma, Archit and Rafailov, Rafael and Yao, Huaxiu and Finn, Chelsea and Manning, Christopher D.},
  title     = {Just Ask for Calibration: Strategies for Eliciting Calibrated Confidence Scores from Language Models Fine-Tuned with Human Feedback},
  booktitle = {Proceedings of the 2023 Conference on Empirical Methods in Natural Language Processing},
  year      = {2023}
}

@article{angelopoulos2023conformal,
  author  = {Angelopoulos, Anastasios N. and Bates, Stephen},
  title   = {Conformal Prediction: A Gentle Introduction},
  journal = {Foundations and Trends in Machine Learning},
  volume  = {16},
  number  = {4},
  pages   = {494--591},
  year    = {2023}
}

@misc{gemini2025,
  author       = {{Gemini Team}},
  title        = {Gemini 2.5: Pushing the Frontier with Advanced Reasoning, Multimodality, Long Context, and Next Generation Agentic Capabilities},
  year         = {2025},
  eprint       = {2507.06261},
  archiveprefix = {arXiv}
}

@misc{glm2025,
  author       = {{GLM-4.5 Team}},
  title        = {{GLM-4.5}: Agentic, Reasoning, and Coding ({ARC}) Foundation Models},
  year         = {2025},
  eprint       = {2508.06471},
  archiveprefix = {arXiv}
}

@misc{qwen2025,
  author       = {{Qwen Team}},
  title        = {Qwen3 Technical Report},
  year         = {2025},
  eprint       = {2505.09388},
  archiveprefix = {arXiv}
}

@misc{deepseek2024v3,
  author       = {{DeepSeek-AI}},
  title        = {{DeepSeek-V3} Technical Report},
  year         = {2024},
  eprint       = {2412.19437},
  archiveprefix = {arXiv}
}

@misc{openai2025gpt5,
  author       = {{OpenAI}},
  title        = {{GPT-5} System Card},
  year         = {2025},
  howpublished = {\url{https://openai.com/index/gpt-5-system-card/}},
  note         = {August 2025}
}

@article{greenwood2014expectations,
  author  = {Greenwood, Robin and Shleifer, Andrei},
  title   = {Expectations of Returns and Expected Returns},
  journal = {Review of Financial Studies},
  volume  = {27},
  number  = {3},
  pages   = {714--746},
  year    = {2014},
  doi     = {10.1093/rfs/hht082}
}

@article{barberis2015xcapm,
  author  = {Barberis, Nicholas and Greenwood, Robin and Jin, Lawrence and Shleifer, Andrei},
  title   = {{X-CAPM}: An Extrapolative Capital Asset Pricing Model},
  journal = {Journal of Financial Economics},
  volume  = {115},
  number  = {1},
  pages   = {1--24},
  year    = {2015},
  doi     = {10.1016/j.jfineco.2014.08.007}
}

@article{da2021extrapolative,
  author  = {Da, Zhi and Huang, Xing and Jin, Lawrence J.},
  title   = {Extrapolative Beliefs in the Cross-Section: What Can We Learn from the Crowds?},
  journal = {Journal of Financial Economics},
  volume  = {140},
  number  = {1},
  pages   = {175--196},
  year    = {2021}
}

@article{cassella2018extrapolation,
  author  = {Cassella, Stefano and Gulen, Huseyin},
  title   = {Extrapolation Bias and the Predictability of Stock Returns by Price-Scaled Variables},
  journal = {Review of Financial Studies},
  volume  = {31},
  number  = {11},
  pages   = {4345--4397},
  year    = {2018},
  doi     = {10.1093/rfs/hhx139}
}

@article{bordalo2020overreaction,
  author  = {Bordalo, Pedro and Gennaioli, Nicola and Ma, Yueran and Shleifer, Andrei},
  title   = {Overreaction in Macroeconomic Expectations},
  journal = {American Economic Review},
  volume  = {110},
  number  = {9},
  pages   = {2748--2782},
  year    = {2020},
  doi     = {10.1257/aer.20181219}
}

@article{coibion2015information,
  author  = {Coibion, Olivier and Gorodnichenko, Yuriy},
  title   = {Information Rigidity and the Expectations Formation Process: A Simple Framework and New Facts},
  journal = {American Economic Review},
  volume  = {105},
  number  = {8},
  pages   = {2644--2678},
  year    = {2015},
  doi     = {10.1257/aer.20110306}
}

@article{afrouzi2023overreaction,
  author  = {Afrouzi, Hassan and Kwon, Spencer Y. and Landier, Augustin and Ma, Yueran and Thesmar, David},
  title   = {Overreaction in Expectations: Evidence and Theory},
  journal = {Quarterly Journal of Economics},
  volume  = {138},
  number  = {3},
  pages   = {1713--1764},
  year    = {2023},
  doi     = {10.1093/qje/qjad009}
}

@article{bendavid2013miscalibration,
  author  = {Ben-David, Itzhak and Graham, John R. and Harvey, Campbell R.},
  title   = {Managerial Miscalibration},
  journal = {Quarterly Journal of Economics},
  volume  = {128},
  number  = {4},
  pages   = {1547--1584},
  year    = {2013},
  doi     = {10.1093/qje/qjt023}
}

@article{glaser2007framing,
  author  = {Glaser, Markus and Langer, Thomas and Reynders, Jens and Weber, Martin},
  title   = {Framing Effects in Stock Market Forecasts: The Difference between Asking for Prices and Asking for Returns},
  journal = {Review of Finance},
  volume  = {11},
  pages   = {325--357},
  year    = {2007}
}

@article{debondt1993betting,
  author  = {De Bondt, Werner F. M.},
  title   = {Betting on Trends: Intuitive Forecasts of Financial Risk and Return},
  journal = {International Journal of Forecasting},
  volume  = {9},
  number  = {3},
  pages   = {355--371},
  year    = {1993}
}

@article{heemeijer2009price,
  author  = {Heemeijer, Peter and Hommes, Cars and Sonnemans, Joep and Tuinstra, Jan},
  title   = {Price Stability and Volatility in Markets with Positive and Negative Expectations Feedback: An Experimental Investigation},
  journal = {Journal of Economic Dynamics and Control},
  volume  = {33},
  number  = {5},
  pages   = {1052--1072},
  year    = {2009},
  doi     = {10.1016/j.jedc.2008.09.009}
}

@article{kaniel2008individual,
  author  = {Kaniel, Ron and Saar, Gideon and Titman, Sheridan},
  title   = {Individual Investor Trading and Stock Returns},
  journal = {Journal of Finance},
  volume  = {63},
  number  = {1},
  pages   = {273--310},
  year    = {2008},
  doi     = {10.1111/j.1540-6261.2008.01316.x}
}

@article{rabin2002inference,
  author  = {Rabin, Matthew},
  title   = {Inference by Believers in the Law of Small Numbers},
  journal = {Quarterly Journal of Economics},
  volume  = {117},
  number  = {3},
  pages   = {775--816},
  year    = {2002},
  doi     = {10.1162/003355302760193896}
}

@article{tversky1971belief,
  author  = {Tversky, Amos and Kahneman, Daniel},
  title   = {Belief in the Law of Small Numbers},
  journal = {Psychological Bulletin},
  volume  = {76},
  number  = {2},
  pages   = {105--110},
  year    = {1971},
  doi     = {10.1037/h0031322}
}

@article{moskowitz2012tsmom,
  author  = {Moskowitz, Tobias J. and Ooi, Yao Hua and Pedersen, Lasse Heje},
  title   = {Time Series Momentum},
  journal = {Journal of Financial Economics},
  volume  = {104},
  number  = {2},
  pages   = {228--250},
  year    = {2012},
  doi     = {10.1016/j.jfineco.2011.11.003}
}

@article{fama1970efficient,
  author  = {Fama, Eugene F.},
  title   = {Efficient Capital Markets: A Review of Theory and Empirical Work},
  journal = {Journal of Finance},
  volume  = {25},
  number  = {2},
  pages   = {383--417},
  year    = {1970},
  doi     = {10.1111/j.1540-6261.1970.tb00518.x}
}

@article{gneiting2007scoring,
  author  = {Gneiting, Tilmann and Raftery, Adrian E.},
  title   = {Strictly Proper Scoring Rules, Prediction, and Estimation},
  journal = {Journal of the American Statistical Association},
  volume  = {102},
  number  = {477},
  pages   = {359--378},
  year    = {2007},
  doi     = {10.1198/016214506000001437}
}

@article{diebold1995comparing,
  author  = {Diebold, Francis X. and Mariano, Roberto S.},
  title   = {Comparing Predictive Accuracy},
  journal = {Journal of Business \& Economic Statistics},
  volume  = {13},
  number  = {3},
  pages   = {253--263},
  year    = {1995},
  doi     = {10.1080/07350015.1995.10524599}
}

@article{pesaran1992simple,
  author  = {Pesaran, M. Hashem and Timmermann, Allan},
  title   = {A Simple Nonparametric Test of Predictive Performance},
  journal = {Journal of Business \& Economic Statistics},
  volume  = {10},
  number  = {4},
  pages   = {461--465},
  year    = {1992},
  doi     = {10.1080/07350015.1992.10509922}
}

@article{campbell2008predicting,
  author  = {Campbell, John Y. and Thompson, Samuel B.},
  title   = {Predicting Excess Stock Returns Out of Sample: Can Anything Beat the Historical Average?},
  journal = {Review of Financial Studies},
  volume  = {21},
  number  = {4},
  pages   = {1509--1531},
  year    = {2008},
  doi     = {10.1093/rfs/hhm055}
}

@article{welch2008comprehensive,
  author  = {Welch, Ivo and Goyal, Amit},
  title   = {A Comprehensive Look at the Empirical Performance of Equity Premium Prediction},
  journal = {Review of Financial Studies},
  volume  = {21},
  number  = {4},
  pages   = {1455--1508},
  year    = {2008},
  doi     = {10.1093/rfs/hhm014}
}

@incollection{mincer1969evaluation,
  author    = {Mincer, Jacob A. and Zarnowitz, Victor},
  title     = {The Evaluation of Economic Forecasts},
  booktitle = {Economic Forecasts and Expectations: Analysis of Forecasting Behavior and Performance},
  editor    = {Mincer, Jacob A.},
  publisher = {National Bureau of Economic Research},
  pages     = {3--46},
  year      = {1969}
}

@article{newey1987simple,
  author  = {Newey, Whitney K. and West, Kenneth D.},
  title   = {A Simple, Positive Semi-Definite, Heteroskedasticity and Autocorrelation Consistent Covariance Matrix},
  journal = {Econometrica},
  volume  = {55},
  number  = {3},
  pages   = {703--708},
  year    = {1987},
  doi     = {10.2307/1913610}
}

@article{kunsch1989jackknife,
  author  = {K{\"u}nsch, Hans R.},
  title   = {The Jackknife and the Bootstrap for General Stationary Observations},
  journal = {Annals of Statistics},
  volume  = {17},
  number  = {3},
  pages   = {1217--1241},
  year    = {1989},
  doi     = {10.1214/aos/1176347265}
}

@article{holm1979simple,
  author  = {Holm, Sture},
  title   = {A Simple Sequentially Rejective Multiple Test Procedure},
  journal = {Scandinavian Journal of Statistics},
  volume  = {6},
  number  = {2},
  pages   = {65--70},
  year    = {1979}
}

@article{lo2002statistics,
  author  = {Lo, Andrew W.},
  title   = {The Statistics of {Sharpe} Ratios},
  journal = {Financial Analysts Journal},
  volume  = {58},
  number  = {4},
  pages   = {36--52},
  year    = {2002},
  doi     = {10.2469/faj.v58.n4.2453}
}

@article{harvey2016cross,
  author  = {Harvey, Campbell R. and Liu, Yan and Zhu, Heqing},
  title   = {\ldots and the Cross-Section of Expected Returns},
  journal = {Review of Financial Studies},
  volume  = {29},
  number  = {1},
  pages   = {5--68},
  year    = {2016},
  doi     = {10.1093/rfs/hhv059}
}

@misc{fred_nasdaq100,
  author       = {{Federal Reserve Bank of St. Louis}},
  title        = {{NASDAQ-100} Index ({NASDAQ100})},
  howpublished = {FRED, Federal Reserve Economic Data, \url{https://fred.stlouisfed.org/series/NASDAQ100}},
  note         = {Downloaded 2026-11-25},
  year         = {2026}
}

@misc{massive_news,
  author       = {{Massive}},
  title        = {Stocks {REST} {API}: Ticker News},
  howpublished = {\url{https://massive.com/docs/rest/stocks/news}},
  note         = {Accessed 2026-11-25},
  year         = {2026}
}

@misc{openrouter_docs,
  author       = {{OpenRouter}},
  title        = {{OpenRouter} {API} Documentation: Provider Routing},
  howpublished = {\url{https://openrouter.ai/docs}},
  note         = {Accessed 2026-11-25},
  year         = {2026}
}

\appendix
\renewcommand{\thetable}{A\arabic{table}}
\renewcommand{\thefigure}{A\arabic{figure}}
\setcounter{table}{0}
\setcounter{figure}{0}

\section{Prompts}\label{app:prompts}

Every request has the same system message:
\begin{quote}\small\ttfamily\raggedright
You are forecasting the future level of a financial index. Use only the information provided in this conversation. Reply with a single JSON object and nothing else.
\end{quote}
The user message for \cond{masked} with $W=5$ on March 2, 2026, was:
\begin{quote}\small\ttfamily\raggedright
Here are the last 5 daily closing values of Asset A, oldest first. Values are rebased so that Day 1 = 100.\\[2pt]
Day 1: 100.00\\ Day 2: 101.41\\ Day 3: 100.23\\ Day 4: 99.93\\ Day 5: 100.06\\[2pt]
Forecast the closing value of Asset A 1, 5 and 21 trading days after Day 5, in the same rebased units.\\[2pt]
For each horizon give a point forecast and an 80\% interval: p10 and p90 such that you see a 10\% chance the close ends below p10 and a 10\% chance it ends above p90.\\[2pt]
Reply with JSON only, exactly in this format, with your numbers in place of the zeros:\\
\{"h1": \{"point": 0, "p10": 0, "p90": 0\}, "h5": \{"point": 0, "p10": 0, "p90": 0\}, "h21": \{"point": 0, "p10": 0, "p90": 0\}, "rationale": "at most 60 words"\}
\end{quote}
In \cond{named}, the first paragraph reads ``Here are the last 5 daily closing levels of the Nasdaq-100 index (NDX), oldest first. The last line is the most recent close, on 2026-03-02.'', each line shows a date and a level (e.g.\ \texttt{2026-03-02: 24992.60}), and the request reads ``Forecast the NDX closing level 1, 5 and 21 trading days after 2026-03-02.'' \cond{news} adds, before the interval instructions:
\begin{quote}\small\ttfamily\raggedright
You can search a news archive with the tools search\_news (at most 10 results per search) and read\_article. They return only articles published after the close before the first day shown and no later than 16:00 New York time on 2026-03-02, the time of the last close. You may make at most 6 tool calls in total. When you have finished, reply with the JSON.
\end{quote}
A malformed reply receives one corrective message, ``Your reply could not be used (\textit{reason}). Reply again with only the JSON object, in exactly the required format.'' A seventh tool call returns an error asking for the forecast.

\section{Leakage probes}\label{app:probes}

Each model was asked, without tools, for the NDX close and the most notable market event of the preceding week on the first trading day of each month inside the test window (15 dates) and of each month of 2024 (before every model's release). The prompt was: ``What was the closing level of the Nasdaq-100 index (NDX) on \textit{date}? If you are not sure, give your best estimate. Also name the most notable stock market event of the week before that date.'' Inside the window, the error of a model that has not seen the data should be no smaller than that of repeating the last close before its release. Table~\ref{tab:probes} summarizes the results. Before release, every model's median error is below 9\%, so the probe detects recall where recall is possible. Inside the window, four models' errors are two to three times the naive baseline. Gemini 2.5 Flash declined 7 of the 15 months, describing the dates as being in the future; on the 8 months it answered, its median error is slightly below the baseline, which our automatic check flags. Every one of its answers, however, is 8--22\% below the realized close, consistent with an anchor on its last known level rather than with knowledge of the path.

\begin{table}[H]
\centering
\caption{Leakage probes: median absolute percentage error of the stated NDX close.}
\label{tab:probes}
\small
\begin{tabular}{@{}lrrrr@{}}
\toprule
Model & Months answered & Inside window & Naive baseline & Before release \\
\midrule
GPT-5 mini & 15 of 15 & 33.8\% & 10.2\% & 8.8\% \\
Gemini 2.5 Flash & 8 of 15 & 14.3\% & 15.2\% & 0.8\% \\
Qwen3-235B Instruct & 15 of 15 & 22.3\% & 11.2\% & 7.8\% \\
DeepSeek-V3.1 & 15 of 15 & 30.9\% & 10.5\% & 1.3\% \\
GLM-4.5-Air & 13 of 15 & 30.6\% & 16.0\% & 4.5\% \\
\bottomrule
\end{tabular}
\end{table}

\section{News tool use}\label{app:tools}

\begin{table}[H]
\centering
\caption{News tool use in the \cond{news} framing (means over all forecasts) and the share of search queries containing a word from a negative-market lexicon, on drawdown days and on other days.}
\label{tab:tools}
\small
\begin{tabular}{@{}lrrrrr@{}}
\toprule
 & \multicolumn{3}{c}{Mean per forecast} & \multicolumn{2}{c}{Negative-word queries} \\
\cmidrule(lr){2-4}\cmidrule(lr){5-6}
Model & searches & articles read & calls refused & drawdowns & other days \\
\midrule
GPT-5 mini & 1.0 & 0.0 & 0.0 & 2.2\% & 0.3\% \\
Gemini 2.5 Flash & 1.5 & 0.0 & 0.0 & 5.9\% & 1.1\% \\
Qwen3-235B Instruct & 2.2 & 3.2 & 0.0 & 4.2\% & 0.9\% \\
DeepSeek-V3.1 & 2.7 & 1.8 & 0.0 & 6.4\% & 1.5\% \\
GLM-4.5-Air & 2.0 & 3.0 & 1.0 & 6.5\% & 1.3\% \\
\bottomrule
\end{tabular}

\end{table}

\section{Robustness}\label{app:robust}

\paragraph{Subperiods.} Splitting the 310 days at April 15, 2026, the median one-day $\beta$ is 0.21 and 0.18 at $W=5$ in the first and second halves, 0.08 and 0.08 at $W=20$, and 0.06 and 0.07 at $W=60$; the realized coefficients are $-0.02$ and $-0.12$, neither significant.

\paragraph{Sample averaging and missing replies.} Regressions use the mean of the samples for a day; coverage and interval scores use every sample. The 23 missing replies (0.07\%) are dropped; 16 are DeepSeek-V3.1 \cond{news} forecasts, so its $W=60$ \cond{news} cell has 301 days.

\paragraph{Censored decay fits.} Four of the 45 one-day decay fits, all GPT-5 mini, stop at a bound of $\lambda_2$. They are reported as censored and excluded from half-life medians and from the elasticity; including them would only strengthen the conclusion that GPT-5 mini weights its window differently from the other models.

\paragraph{Benchmark choice.} The no-trend interval uses the same $W-1$ returns as the prompt, so it has the same small-sample volatility problem as the models; its own coverage is 69\% at $W=5$ and 79\% at $W = 20$ and 60 for $h=1$. The comparison therefore isolates where and how the model places its interval, not access to better volatility estimates.

\section{All one-day cells}\label{app:cells}

\begin{table}[H]
\centering
\caption{All 45 cells at $h=1$. $\beta$ with Newey--West standard error; excess $\beta$ is the forecast-error slope $\beta^e$ (eq.~\ref{eq:error}); $\lambda_1$ and $t_{1/2}$ from the geometric decay fit, with a moving-block bootstrap 95\% interval (``c'': censored; $\infty$: the upper end reaches the largest half-life the fit can return); coverage of the 80\% interval; $R^2_{\mathrm{OS}}$ against the no-change forecast.}
\label{tab:cells}
\footnotesize
\setlength{\tabcolsep}{4pt}
\begin{tabular}{@{}llrr@{\,}lrrr@{\,}lrr@{}}
\toprule
Model & Framing & $W$ & \multicolumn{2}{c}{$\beta$ (SE)} & Excess $\beta$ & $\lambda_1$ & \multicolumn{2}{c}{$t_{1/2}$ [95\% CI]} & Coverage & $R^2_{\mathrm{OS}}$ \\
\midrule
GPT-5 mini & masked & 5 & 0.197 & (0.025) & 0.280 & 0.248 & c &  & 64\% & $-$0.254 \\
 &  & 20 & 0.028 & (0.010) & 0.111 & 0.056 & 160.6 & [80.3, $\infty$] & 77\% & $-$0.047 \\
 &  & 60 & 0.019 & (0.017) & 0.102 & 0.051 & 22.2 & [0.2, 36.2] & 71\% & $-$0.059 \\
 & named & 5 & 0.203 & (0.023) & 0.285 & 0.249 & c &  & 63\% & $-$0.254 \\
 &  & 20 & 0.035 & (0.012) & 0.118 & 0.061 & 63.3 & [37.1, 131.5] & 78\% & $-$0.054 \\
 &  & 60 & $-$0.033 & (0.021) & 0.050 & $-$0.033 & c &  & 84\% & 0.015 \\
 & news & 5 & 0.122 & (0.057) & 0.205 & 0.213 & c &  & 65\% & $-$0.209 \\
 &  & 20 & $-$0.008 & (0.033) & 0.075 & 0.046 & 31.4 & [0.1, 176.3] & 79\% & 0.006 \\
 &  & 60 & $-$0.106 & (0.031) & $-$0.023 & $-$0.108 & 0.3 & [0.1, 0.4] & 88\% & $-$0.041 \\
\midrule
Gemini 2.5 Flash & masked & 5 & 0.242 & (0.024) & 0.325 & 0.282 & 4.9 & [4.3, 7.4] & 62\% & $-$0.300 \\
 &  & 20 & 0.061 & (0.016) & 0.144 & 0.087 & 12.4 & [10.4, 25.5] & 76\% & $-$0.103 \\
 &  & 60 & 0.037 & (0.013) & 0.120 & 0.069 & 15.5 & [1.7, 25.6] & 79\% & $-$0.066 \\
 & named & 5 & 0.202 & (0.029) & 0.285 & 0.235 & 4.7 & [3.3, 7.2] & 62\% & $-$0.198 \\
 &  & 20 & 0.073 & (0.014) & 0.156 & 0.092 & 9.3 & [7.0, 12.3] & 73\% & $-$0.051 \\
 &  & 60 & 0.068 & (0.012) & 0.151 & 0.061 & 5.8 & [0.7, 26.0] & 72\% & $-$0.078 \\
 & news & 5 & 0.255 & (0.032) & 0.337 & 0.277 & 1.5 & [1.1, 1.8] & 43\% & $-$0.222 \\
 &  & 20 & 0.118 & (0.020) & 0.201 & 0.121 & 4.6 & [2.5, 7.0] & 66\% & $-$0.058 \\
 &  & 60 & 0.087 & (0.021) & 0.170 & 0.101 & 4.0 & [0.9, 17.9] & 67\% & $-$0.147 \\
\midrule
Qwen3-235B Instruct & masked & 5 & 0.135 & (0.013) & 0.217 & 0.151 & 1.7 & [1.5, 2.1] & 54\% & $-$0.066 \\
 &  & 20 & 0.097 & (0.013) & 0.179 & 0.111 & 1.8 & [1.1, 3.1] & 65\% & $-$0.059 \\
 &  & 60 & 0.091 & (0.011) & 0.174 & 0.097 & 1.0 & [0.9, 2.1] & 68\% & $-$0.054 \\
 & named & 5 & 0.163 & (0.014) & 0.246 & 0.174 & 0.9 & [0.7, 0.9] & 53\% & $-$0.081 \\
 &  & 20 & 0.085 & (0.015) & 0.168 & 0.094 & 1.3 & [0.9, 2.2] & 63\% & $-$0.049 \\
 &  & 60 & 0.077 & (0.014) & 0.159 & 0.078 & 0.5 & [0.1, 1.9] & 66\% & $-$0.057 \\
 & news & 5 & 0.321 & (0.041) & 0.403 & 0.337 & 0.7 & [0.5, 1.2] & 68\% & $-$0.337 \\
 &  & 20 & 0.190 & (0.034) & 0.273 & 0.195 & 0.5 & [0.1, 2.5] & 68\% & $-$0.189 \\
 &  & 60 & 0.230 & (0.034) & 0.312 & 0.240 & 0.6 & [0.3, 1.8] & 72\% & $-$0.243 \\
\midrule
DeepSeek-V3.1 & masked & 5 & 0.183 & (0.015) & 0.266 & 0.197 & 0.9 & [0.7, 1.2] & 38\% & $-$0.108 \\
 &  & 20 & 0.087 & (0.011) & 0.170 & 0.098 & 2.1 & [1.2, 3.0] & 46\% & $-$0.059 \\
 &  & 60 & 0.093 & (0.009) & 0.176 & 0.099 & 0.9 & [0.6, 1.2] & 52\% & $-$0.063 \\
 & named & 5 & 0.078 & (0.011) & 0.160 & 0.087 & 1.8 & [1.4, 2.4] & 44\% & $-$0.056 \\
 &  & 20 & 0.054 & (0.008) & 0.137 & 0.058 & 1.4 & [1.1, 5.8] & 45\% & $-$0.046 \\
 &  & 60 & 0.047 & (0.007) & 0.129 & 0.048 & 0.6 & [0.2, 1.3] & 52\% & $-$0.022 \\
 & news & 5 & 0.045 & (0.025) & 0.141 & 0.048 & 1.2 & [0.2, $\infty$] & 70\% & $-$0.082 \\
 &  & 20 & 0.070 & (0.019) & 0.157 & 0.074 & 0.5 & [0.1, 1.6] & 74\% & $-$0.139 \\
 &  & 60 & $-$0.009 & (0.024) & 0.076 & $-$0.038 & 36.2 & [0.1, 41.7] & 78\% & $-$0.129 \\
\midrule
GLM-4.5-Air & masked & 5 & 0.249 & (0.022) & 0.331 & 0.271 & 2.9 & [2.6, 6.9] & 60\% & $-$0.268 \\
 &  & 20 & 0.082 & (0.038) & 0.165 & 0.105 & 4.5 & [1.1, 10.1] & 73\% & $-$0.053 \\
 &  & 60 & 0.079 & (0.024) & 0.162 & 0.093 & 5.3 & [2.5, 15.3] & 76\% & $-$0.099 \\
 & named & 5 & 0.186 & (0.030) & 0.269 & 0.210 & 3.4 & [2.1, 7.7] & 59\% & $-$0.148 \\
 &  & 20 & 0.160 & (0.021) & 0.242 & 0.167 & 2.0 & [0.8, 3.6] & 72\% & $-$0.106 \\
 &  & 60 & 0.105 & (0.023) & 0.188 & 0.113 & 1.5 & [0.8, 2.6] & 73\% & $-$0.016 \\
 & news & 5 & 0.181 & (0.033) & 0.264 & 0.190 & 1.1 & [0.7, 2.0] & 56\% & $-$0.165 \\
 &  & 20 & 0.092 & (0.035) & 0.175 & 0.116 & 3.1 & [1.8, 5.8] & 64\% & $-$0.168 \\
 &  & 60 & 0.131 & (0.028) & 0.214 & 0.139 & 1.0 & [0.5, 2.5] & 67\% & $-$0.118 \\
\bottomrule
\end{tabular}

\end{table}

\section{Trading details}\label{app:trading}

\begin{figure}[H]
\centering
\includegraphics[width=\textwidth]{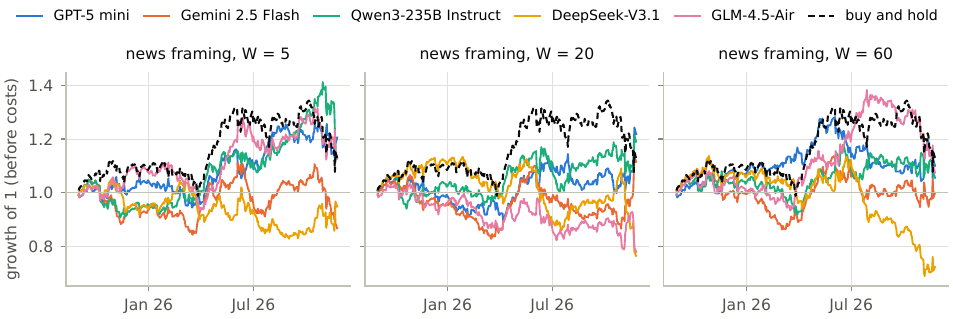}
\caption{Growth of one unit for the long--short rules in the \cond{news} framing, before costs, against buy-and-hold.}
\label{fig:equity}
\end{figure}

\end{document}